%% file: main.tex
\documentclass[10pt,twocolumn,letterpaper]{article}

\usepackage[pagenumbers]{wacv} 

\usepackage{tabularx}

\definecolor{wacvblue}{rgb}{0.21,0.49,0.74}
\usepackage[pagebackref,breaklinks,colorlinks,allcolors=wacvblue]{hyperref}

\def\wacvPaperID{42} 
\def\confName{WACV D4VFM}
\def\confYear{2027}

\renewcommand{\paragraph}[1]{%
  \par\vspace{0.5em}
  \noindent\textbf{#1}%
}

\title{ANuC: An Annotated Dataset of Historical Nuclear Test Imagery for Explosion Cloud Detection and Analysis}

\author{Darien Booth \qquad Joel Khristy \qquad Abhilasha Saroj \qquad Pablo Moresco \\
Oak Ridge National Laboratory\\
1 Bethel Valley Rd, Oak Ridge, TN 37830, USA\\
{\tt\small \{boothdj, khristyjj, sarojaj, morescopd\}@ornl.gov}
}

\begin{document}
\maketitle

\begingroup
\renewcommand{\thefootnote}{}
\footnotetext{This manuscript has been authored by UT-Battelle, LLC, under contract DE-AC05-00OR22725 with the US Department of Energy (DOE). The US government retains and the publisher, by accepting the article for publication, acknowledges that the US government retains a nonexclusive, paid-up, irrevocable, worldwide license to publish or reproduce the published form of this manuscript, or allow others to do so, for US government purposes. DOE will provide public access to these results of federally sponsored research in accordance with the \href{https://www.energy.gov/doe-public-access-plan}{DOE Public Access Plan}.}
\endgroup

\input{sec/0_abstract}    
\input{sec/1_intro}

\input{sec/2_related_work}
\input{sec/3_dataset}

\input{sec/4_performance_eval}
\input{sec/5_conclusion}
\input{sec/6_ack}
{
    \small
    \bibliographystyle{ieeenat_fullname}
    \bibliography{main}
}

\end{document}

%% file: sec/0_abstract.tex
\begin{abstract}
Film records of nuclear tests can be a useful source of data to inform vision models regarding the existence and analysis of such rare events. Computer vision techniques have the potential to expedite the analysis of those records, yet there is a scarcity of properly  annotated imagery sets. This paper presents the Annotated Nuclear Cloud (ANuC) dataset, a collection of 896 nuclear cloud annotated images from 113 films of 40 atmospheric nuclear detonations. The dataset provides labels for key observable features found in the evolution of an above-ground explosion cloud, namely its components---the cap, stem, and pedestal---as well as the overall cloud structure. In addition to serving as a benchmark, the dataset may support the training and fine-tuning of object detectors in a domain where labeled data is scarce. To showcase the practicality of this, we fine-tune several object detectors on the dataset, with RF-DETR-L achieving the highest $\mathrm{mAP}_{50:95}$ score of 0.761. Furthermore, these results indicate that the annotations are suitable for semi-automated pre-annotation of similar cloud imagery to expand the dataset, and for subsequently tuning explosion cloud detection models with significantly less effort.
\end{abstract}

%% file: sec/1_intro.tex
\section{Introduction}
\label{sec:intro}

Above-ground nuclear detonations produce visually distinct atmospheric clouds whose structure and evolution can provide useful information about the explosion. With machine learning strategies, analyzing the cloud's features over time could support nuclear forensics and emergency response activities. However, annotated nuclear cloud imagery for training such systems remains limited.

From 1945 to 1962, the United States performed 210 atmospheric nuclear tests \cite{NNSA2015}, many of which were recorded on film by Edgerton, Germeshausen, and Grier (EG\&G). These films represent one of the most comprehensive collections of nuclear detonation imagery \cite{Kuran2006}. Recent high quality digital scans produced at Lawrence Livermore National Laboratory (LLNL) \cite{SpriggsGaunt2011} have preserved these records and enabled the application of modern computational tools.

Although historical nuclear test images are available, they are typically unlabeled and difficult to use for training detectors. Prior work \cite{Vanexel2026,Khristy2026} has primarily focused on the fireball stage, while wildfire smoke and volcanic plumes from related datasets do not exhibit the distinctive characteristics of atmospheric nuclear clouds. To address this limitation, we introduce the Annotated Nuclear Cloud dataset (ANuC) with 896 labeled images of explosion clouds. The dataset provides consistent labels for major cloud attributes and supports the development of object detectors. We evaluate multiple fine-tuned detection models and show that models tuned on the dataset can support semi-automated pre-annotation of similar nuclear detonation imagery. These models may also support discernment of explosion events based on cloud structure. Our contributions are as follows:

\begin{enumerate}
    \item We present a new annotated dataset of nuclear detonation imagery.
    \item We clearly define and label key characteristics of the explosion cloud structure.
    \item We provide a performance evaluation, showing that the dataset can effectively support detector training for identifying explosion incidents and for assisting in annotation workflows.
\end{enumerate}

%% file: sec/2_related_work.tex
\section{Related Work}
\label{sec:related_work}

\subsection{Fireball Analysis of Nuclear Detonations}

Previous work has demonstrated the use of computer vision for analyzing nuclear detonation imagery. In \cite{SchmittPeterson2016}, machine learning algorithms were used to detect bright features within the fireball stage of an explosion, leading to sequential matching across multiple films, while \cite{Slaughter2014} investigated three-dimensional spatial reconstruction of nuclear fireballs from multiple camera viewpoints. These studies showed that historical nuclear imagery contains useful information that can be analyzed computationally. However, this prior work focused mainly on the initial, well-defined fireball. The later mushroom cloud structure presents a different computer vision problem, as its boundaries and shape are more ambiguous. The dataset presented here therefore targets visual detection and analysis of cloud attributes in above-ground nuclear detonations.


\subsection{Wildfire Smoke}

The visual characteristics of nuclear detonations share similarities with other atmospheric events, such as wildfire smoke. In a previous work \cite{dewangan2022}, the FIgLib dataset and SmokeyNet architecture were introduced, where FIgLib contains 24,800 high resolution images from 315 wildfire sequences, and SmokeyNet leverages temporal information from previous frames to improve tracking. Furthermore, \cite{pesonen2025boreal} also introduced the Boreal Forest Fire dataset, consisting of 4,954 images and 292 video clips collected with UAVs and annotated with bounding boxes, labeled videos, and segmentation masks. Although these datasets address similarly challenging atmospheric phenomena, wildfire smoke develops over extended periods, whereas a nuclear burst is an almost instantaneous event. Thus, smoke datasets are not substitutes for explosion cloud imagery, though they do highlight the importance of dedicated annotations for atmospheric events.


\subsection{Volcanic Plume Detection and Segmentation}

Volcanic plume analysis is another closely related area of computer vision research, as eruptions can produce large atmospheric structures that evolve over time and may be difficult to distinguish from meteorological clouds. In \cite{Torrisi2024}, satellite imagery from the MSG-SEVIRI instrument was used to detect, track, and segment ash clouds from Mount Etna using a UNet-VGG16 model. Another work \cite{d2026guidedsam} presented GuidedSAM-Plume, an expert-guided segmentation framework based on 759 annotated frames collected from ground-based camera systems with varying viewpoints and weather conditions. This work is relevant because plume boundaries, like explosion clouds, can expand, fragment, or merge with existing clouds. Still, volcanic plume datasets are designed for eruptions and do not capture the distinctive visual characteristics of nuclear explosion clouds.


\subsection{Research Standing}
The existing literature provides two foundations for the present dataset. Firstly, prior studies that used the digitized films and photographs of the nuclear tests show that detonation imagery contains valuable visual information that can support feature detection, reconstruction, and physical analysis. Secondly, wildfire smoke and volcanic plume research demonstrates the importance of dedicated datasets for atmospheric incidents, as well as the need for annotations for detection and segmentation. The dataset introduced in this work will deliver annotated nuclear cloud imagery for computer vision detection and analysis of visual characteristics of above-ground nuclear events.  

%% file: sec/3_dataset.tex
\section{ANuC Dataset}
\label{sec:dataset}


\subsection{Dataset Composition}
The digital scans produced by LLNL comprise millions of images from historical nuclear tests at the Nevada Test Site and the Pacific Proving Ground. ANuC contains a small portion of these scans, specifically 896 images from 113 films of 40 atmospheric nuclear detonations. ANuC has up to nine frames from each included film. Many of these events have multiple camera viewpoints, which helps with extracting more information regarding fireball and cloud evolution. Additionally, there are different photographic modes, including positive, negative, color and grayscale.


\subsection{Annotation Scheme}
When a nuclear device explodes, the initial stage is called the fireball. This almost instantaneous release of energy heats the air to tens of thousands of degrees, leading to the formation of a low density region, or fireball. As it rises due to its buoyancy, the fireball cools down by emitting radiation and by entraining surrounding air, eventually leading to condensation of the debris. These particles render the nuclear cloud visible. 

\begin{figure}[tp]
    \centering
    \includegraphics[width=0.5\linewidth]{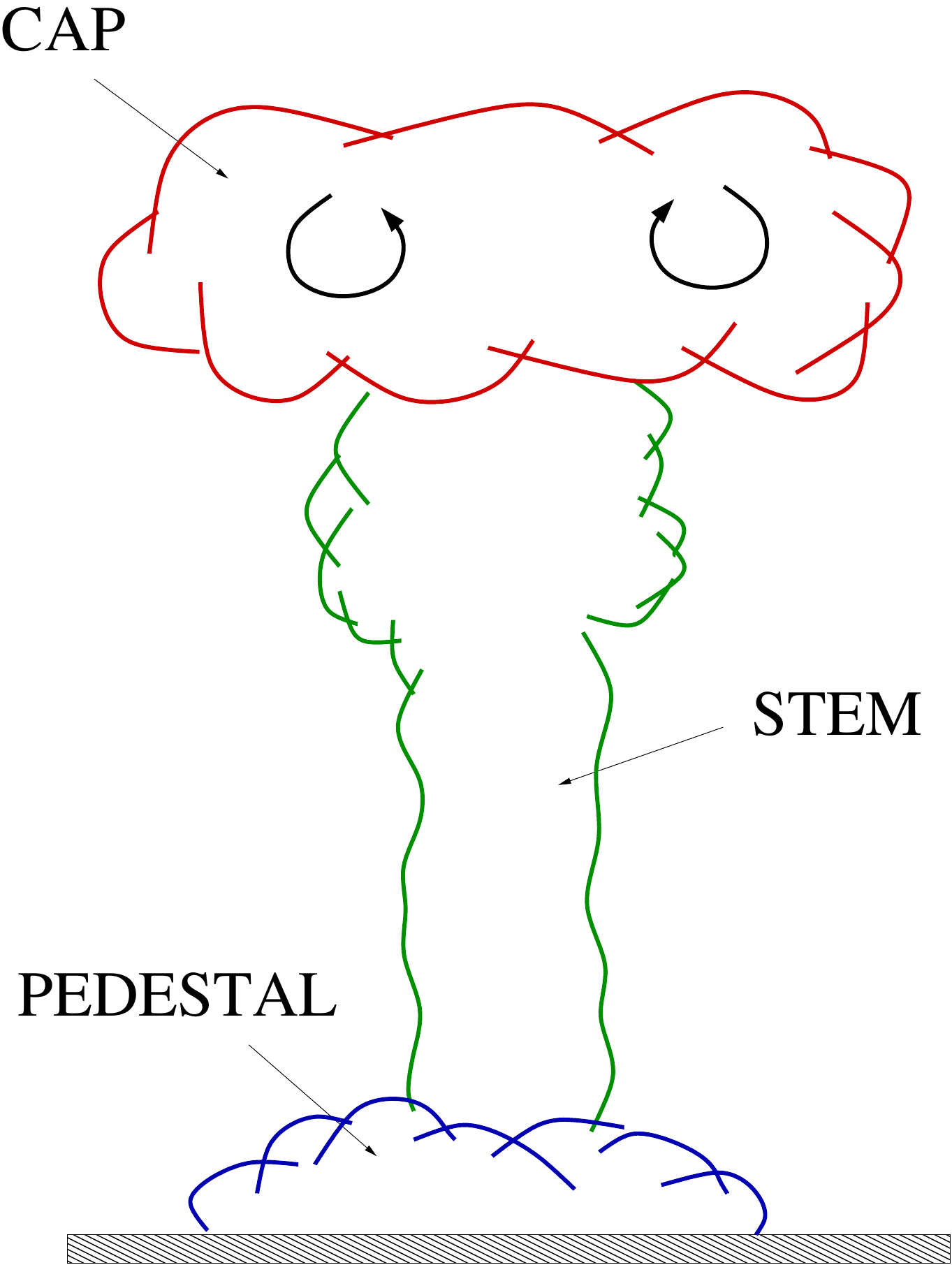}
    \caption{A nuclear cloud nominally has three components. The stem and pedestal are created following ground reflection of the blast wave, and the stem rises due to updraft from the buoyant vortex ring that is created by roll-up of the fireball into a cap.}
    \label{fig:Cloud Parts}
\end{figure}

Discernible components that comprise the nuclear cloud are the cap, stem, and pedestal, shown in \autoref{fig:Cloud Parts}. The pedestal is defined as a base of dust, smoke, and debris that spreads along the ground. The stem is a vertical column that normally connects the ground to the overhead cloud. Lastly, the cap can be found at the very top of the cloud structure, which contains a vortex ring. The boundaries for all regions can appear quite ambiguous, which is explained further in a following section. 

In this dataset, we provide bounding box labels for the cap, stem, pedestal, and the overall cloud. These specific features were chosen as they may provide useful information for future analyses.

\subsection{Annotation Process}
To effectively assign accurate labels for all features of the nuclear cloud, we implement a semi-automated workflow in CVAT~\cite{cvat}. Due to the large variation in cloud appearance across different experiments, manually annotating each image in the dataset would be very time consuming. On the other hand, if a fully automated annotation process were used, we risk the dataset possessing systematic errors. With the semi-automated workflow, a fine-tuned model can handle the majority of the workload, saving significant time and requiring much less human effort.  

The annotation process begins with a subset of 400 manually annotated images that represent a range of nuclear cloud configurations. A pretrained model is fine-tuned on the verified data to satisfactory precision and is later applied to label the remaining unannotated imagery. The output predictions are inspected individually and adjusted as needed.

\subsection{Visual Diversity}
\begin{figure}[htbp]
    \centering
    \includegraphics[width=\linewidth]{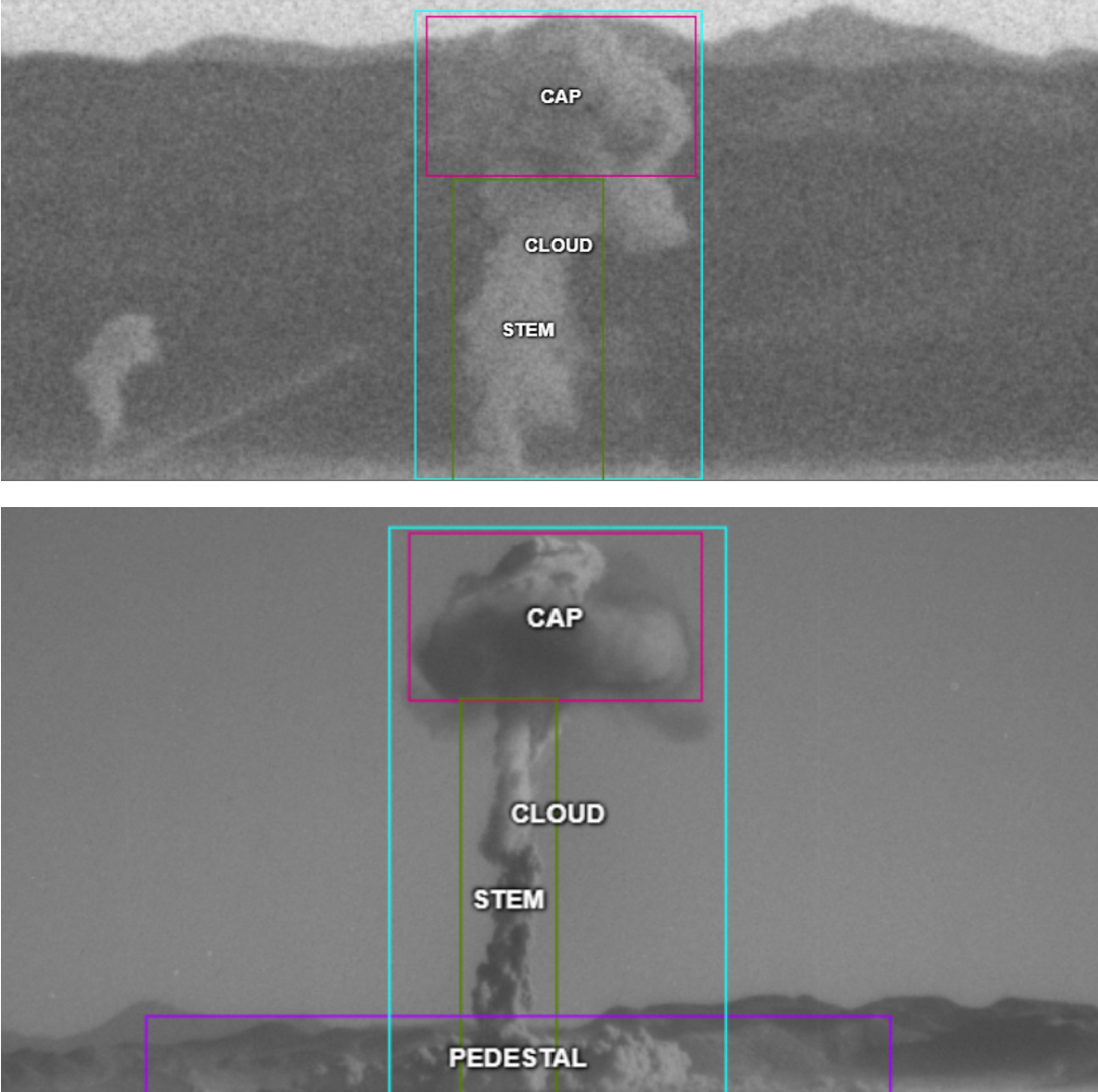}
    \caption{Example images from the ANuC dataset. Top image labels the cloud, cap, and stem, excluding suspended debris. Bottom image labels the cloud, cap, stem, and pedestal, again excluding suspended debris around the cap, and with the wide pedestal extending beyond the overall cloud bounding box.}
    \label{fig:annot_ex}
\end{figure}

External factors like weather conditions, frame quality, occlusions, and illumination can all affect what is included in the final bounding box annotations. Throughout the dataset, there are certain cases in the final bounding box annotations where parcels of the cloud are not included. More specifically, as seen in the top of \autoref{fig:annot_ex}, there is disconnected debris that is excluded from the region of the cap and stem. With careful consideration of preceding frames from the entire test, any parcel that appears to diverge from the cloud is not included within the defined regions. Additionally, this applies to cloud caps that have weakening debris escaping the main vortex ring, as seen in the bottom of \autoref{fig:annot_ex}.

\begin{table*}[t]
  \centering
  \footnotesize
  \begin{tabularx}{\textwidth}{rXXXXX}
    \hline
    \multicolumn{1}{c}{Model} & $\mathrm{mAP}_{50:95}$ & $\mathrm{mAP}_{50}$ & $\mathrm{mAP}_{75}$ & Precision & Recall \\
    \hline
    RF-DETR-L & \textbf{0.761} & \textbf{0.960} & \textbf{0.797} & \textbf{0.935} & \textbf{0.942} \\
    D-FINE-L & 0.713 & 0.897 & \underline{0.764} & 0.839 & \underline{0.896} \\
    RT-DETRv4-L & \underline{0.720} & 0.896 & 0.755 & 0.862 & 0.862 \\
    YOLO26-L & 0.689 & \underline{0.930} & 0.750 & \underline{0.908} & 0.874 \\
    \hline
  \end{tabularx}
  \caption{Overall performance metrics of the four fine-tuned models. RF-DETR-L is the undisputed outperformer on all counts.}
  \label{tab:Model_Results}
\end{table*}

\begin{table*}[ht]
  \centering
  \footnotesize
  \begin{tabularx}{\textwidth}{rXXXXX}
    \hline
    \multicolumn{1}{c}{Cloud component} & $\mathrm{AP}_{50:95}$ & $\mathrm{AP}_{50}$ & $\mathrm{AP}_{75}$ & Precision & Recall \\
    \hline
    Cloud (overall) & 0.966 & 0.998 & 0.982 & 0.986 & 0.993 \\
    Cap & 0.917 & 0.999 & 0.981 & 0.986 & 0.993 \\
    Stem & 0.639 & 0.954 & 0.711 & 0.955 & 0.941 \\
    Pedestal & 0.522 & 0.873 & 0.523 & 0.814 & 0.840 \\
    \hline
  \end{tabularx}
  \caption{Cloud component-wise detection performance metrics of our fine-tuned RF-DETR-L.}
  \label{tab:Cloud_Part_Results}
\end{table*}

%% file: sec/4_performance_eval.tex
\section{Performance Evaluation}
\label{sec:eval}


\subsection{Experiment Setup}
To evaluate the proposed dataset for explosion cloud detection, we select four object detection models for benchmarking: RF-DETR-L~\cite{robinson2026rfdetrneuralarchitecturesearch}, D-FINE-L~\cite{peng2024dfineredefineregressiontask}, RT-DETRv4-L~\cite{liao2026rtdetrv4painlesslyfurtheringrealtime}, and YOLO26-L~\cite{jocher2026ultralyticsyolo26unifiedrealtime}. These models provide a comparison between various transformer architectures and convolutional neural network (CNN)-based detectors.

The dataset is divided into training, validation, and testing subsets with each containing roughly 75\%, 15\%, and 10\% --- 669/139/89 --- of the images. To reduce the possibility of data leakage during training, images from the same nuclear test are grouped together. This prevents visually similar frames from appearing excessively in both the training and testing sets. For model tuning, a learning rate of $1.35 \times 10^{-4}$ and a batch size of 16 are used for all models, with training conducted for 80 epochs and early stopping applied where appropriate. 

For this particular dataset evaluation, all models are fine-tuned. Additionally, the metrics used for evaluation are mean average precision (mAP) at intersection-over-union (IoU) thresholds 0.50-0.95, 0.50, and 0.75, as well as precision and recall. Performance is recorded for the model overall and for each of the individual classes (cap, stem, pedestal, and cloud).


\subsection{Models Tested}
These four models provide a practical benchmark across different architectures.

\paragraph{RF-DETR-L}
RF-DETR \cite{robinson2026rfdetrneuralarchitecturesearch} is selected as a primary transformer-based baseline. Its architecture incorporates the DINOv2 \cite{oquab2024dinov2learningrobustvisual} vision transformer and end-to-end set prediction to deliver state-of-the-art accuracy while maintaining real-time processing speed. 

\paragraph{D-FINE-L}
D-FINE \cite{peng2024dfineredefineregressiontask} is picked as a second transformer-based detector. This architecture uses fine-grained probability distributions instead of fixed coordinates to improve bounding box regression. This model could prove beneficial when identifying ambiguous boundaries. 

\paragraph{RT-DETRv4-L}
RT-DETRv4 \cite{liao2026rtdetrv4painlesslyfurtheringrealtime} is selected as the third transformer-based object detector because it is designed to balance real-time inference speed with detection accuracy. It does this with DINOv3 \cite{simeoni2025dinov3}, a vision foundation model, alongside deep semantic injectors for feature alignment and gradient-guided adaptive modulation for distillation strength adjustment. 

\paragraph{YOLO26-L}
YOLO26 \cite{jocher2026ultralyticsyolo26unifiedrealtime} is included to provide an efficient CNN-based detection baseline. It is comprised of a convolutional architecture with a lighter bounding box regression head, updated training procedure, and support of end-to-end inference without non-maximum suppression.


\subsection{Results}

The results in \autoref{tab:Model_Results} demonstrate the use of our dataset to fine-tune object detection models for analyzing nuclear explosions. Furthermore, the quality of results shows that detectors tuned on our dataset have the potential to assist in annotation workflows. The results are reported using $\mathrm{mAP}_{50:95}$, $\mathrm{mAP}_{50}$, and $\mathrm{mAP}_{75}$, alongside precision and recall. These metrics provide insights into the models' ability to identify nuclear clouds and their components. 

From the compared models, RF-DETR-L achieves the highest $\mathrm{mAP}_{50:95}$ of 0.761, followed by RT-DETRv4-L with a score of 0.720. Differences between their $\mathrm{mAP}_{50}$ and $\mathrm{mAP}_{75}$ scores also provide insight into the localization accuracy of each detector, particularly when identifying clouds having ambiguous boundaries.

\autoref{tab:Cloud_Part_Results} lists the performance of RF-DETR-L at identifying the overall cloud and its different parts. This reveals which components this model can detect better than others. From the results, it is clear that the RF-DETR-L model lacks at localizing the stem and pedestal of the cloud, but is exceptional at marking the cap and cloud. The lower performance for stem and pedestal is less concerning, since the cap is the primary region of interest. The cap contains the vortex ring that drives the cloud's flow, including the main characteristics of the stem. Furthermore, the appearance of the stem and pedestal are greatly influenced by the environment, whereas the cap appears similar across different tests. Consequently, modeling applications generally prioritize the cap versus resolving the stem and pedestal. 

%% file: sec/5_conclusion.tex
\section{Conclusion}
\label{sec:conclusion}


This work introduces ANuC, an annotated image dataset of above-ground nuclear explosions, which may be of benefit to the training of object detection models for cloud evolution analysis. We focus on identifying the evolving cap, stem, pedestal, and overall cloud. Four models---RF-DETR-L, D-FINE-L, RT-DETRv4-L, and YOLO26-L---were selected to establish an initial benchmark across detection architectures. After fine-tuning on ANuC, RF-DETR-L achieved a $\mathrm{mAP}_{50:95}$ of 0.761, identifying the overall cloud and cap sections most accurately. By automating nuclear cloud detection, the models can expedite film analysis for the collection of model validation data, as well as reduce manual intervention in potential real-world monitoring systems. Despite this, challenges remain due to variations in historical image quality, camera viewpoints, atmospheric conditions, and the ambiguous cloud boundaries. Future work includes incorporating temporal information to better characterize the cloud's development across frames, as well as consistently refining stem and pedestal labels in the dataset to improve performance metrics. The historical nuclear test films are an equity of the US government; while many of the images included in the present version of ANuC are subject to information sharing controls under legal regulations, we plan to publish a public version of this dataset---based on LLNL's YouTube playlist of released nuclear test films~\cite{youtube}---to support research in this emerging domain.

%% file: sec/6_ack.tex
\section*{Acknowledgments}
We are grateful to Dr. Gregory Spriggs and James Moye at Lawrence Livermore National Laboratory for providing access to the digital scans of atmospheric nuclear test films.

This work was supported by the US Department of Energy, National Nuclear Security Administration, Office of Defense Nuclear Nonproliferation R\&D.

This work was also supported in part by an appointment to the Education Collaboration at Oak Ridge National Laboratory Program (ECO), sponsored by the US Department of Energy and administered by the Oak Ridge Institute for Science and Education.